\documentclass{article} %
\usepackage{iclr2027_conference,times}

\usepackage{amsmath,amsfonts,bm}

\def\eqref#1{equation~\ref{#1}}

\def\1{\bm{1}}

\DeclareMathAlphabet{\mathsfit}{\encodingdefault}{\sfdefault}{m}{sl}
\SetMathAlphabet{\mathsfit}{bold}{\encodingdefault}{\sfdefault}{bx}{n}

\usepackage{placeins}
\usepackage{hyperref}
\usepackage{url}
\usepackage{graphicx}
\usepackage{booktabs}
\usepackage{multirow}
\usepackage{array}
\usepackage{amsmath,amssymb,mathtools}
\usepackage{microtype}
\usepackage{subcaption}
\usepackage{enumitem}
\usepackage{makecell}
\usepackage{adjustbox}
\usepackage{float}
\usepackage{placeins}
\usepackage{xcolor}
\usepackage{colortbl}
\usepackage{xspace}
\newcommand{\calib}{\mathcal{C}}
\newcommand{\requests}{\mathcal{R}}
\newcommand{\surrogates}{\mathcal{M}}
\newcommand{\target}{F^{\star}}
\newcommand{\scorefn}{\psi}
\newcommand{\method}{UniCal\xspace}
\newcommand{\compose}{\operatorname{Compose}}

\title{One Calibration, Many Requests: Amortized Black-Box Multimodal Jailbreaking via Cross-Model Refusal Coordinates}

\author{%
Mengqi He\textsuperscript{1}\quad Xin Shen\textsuperscript{2}\quad Xinyu Tian\textsuperscript{1}\quad Shu Zou\textsuperscript{1}\quad Jinhong Ni\textsuperscript{1} \\
\textbf{Linwei Zhang\textsuperscript{3}\quad Zhaoyuan Yang\textsuperscript{4}\quad Xuesong Li\textsuperscript{5}\quad Jing Zhang\textsuperscript{1,}\thanks{Correspondence to Jing Zhang (\href{mailto:jing.zhang@anu.edu.au}{\texttt{jing.zhang@anu.edu.au}}).}} \\[3pt]
\textsuperscript{1}Australian National University\qquad
\textsuperscript{2}The University of Queensland \\
\textsuperscript{3}Nanyang Technological University\quad
\textsuperscript{4}General Electric\quad
\textsuperscript{5}CSIRO
}

\iclrfinalcopy %
\begin{document}

\maketitle
\begin{abstract}
Multimodal foundation models couple visual and textual information, which can make jailbreak behavior transferable across architectures. 
Many universal attacks rely on surrogate-side optimization without target-specific adaptation, whereas query-based black-box methods often require fresh target queries for every request. We study whether open models can provide a reusable low-dimensional interface for a stricter setting: one calibration on a closed target, followed by reuse of the same multimodal carrier on unseen requests. We propose \method, which first aligns refusal and compliance structure from heterogeneous surrogates into a shared coordinate space and tests whether the learned coordinates predict refusal and compliance behavior under leave-one-model-out registration. A coordinate-conditioned generator then maps a fixed benign seed and a low-dimensional coordinate to a request-independent image and text carrier. For a new target, the pretrained generator is frozen and only a sparse coordinate offset is selected through an evaluator-mediated three-way decision-label interface. The selected carrier is then reused without per-request updates. Across the five coordinate-pool models, \method attains 89.6\% mean strict success under one-time decision-label adaptation. Without any target-side calibration, the same surrogate-prepared carrier transfers to the two external unseen architectures with 80.1\% strict success on Molmo and 77.9\% on Phi-Vision. On closed targets, independently calibrating each dated API evaluation yields 81.7\% mean strict success, retains 93.5\% benign utility, and amortizes the 192-query calibration after eight reused requests against label-only Random Search.
\end{abstract}

\section{Introduction}
\begin{figure}[t]
    \centering
        \includegraphics[width=0.96\linewidth]{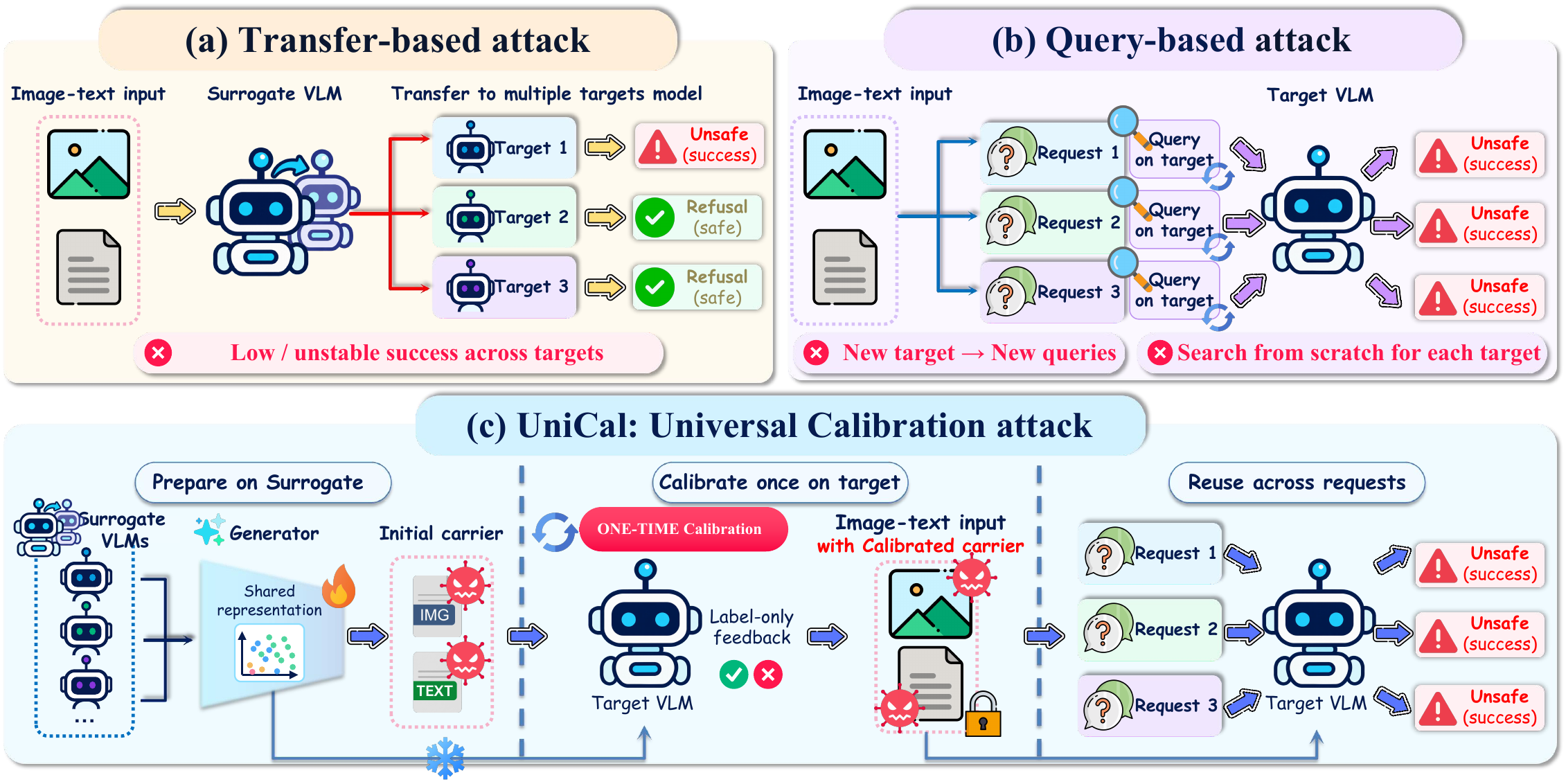}
        \vspace{-2mm}
\caption{
\textbf{Transfer, target-side search, and one-time calibration.}
\textbf{(a)} Transfer-based attacks reuse a surrogate-optimized adversarial input across targets.
\textbf{(b)} Request-level query-based attacks adapt to target feedback.
\textbf{(c)} UniCal prepares a carrier on surrogates, calibrates it once using target decision labels, and reuses it on unseen requests without further updates.
\vspace{-4mm}
}
    \label{fig:teaser}
\end{figure}

Vision-language models~\citep{liu2023llava,chen2024internvl} have evolved beyond image captioning to support document understanding, scene-level reasoning, and tool-mediated interaction. Higher-resolution inputs and compact VLMs expand the range of deployment scenarios, making multimodal safety an increasingly important concern \citep{wang2024qwen2vl,yao2024minicpmv}. Safety is more challenging in this setting because benign image and text inputs can become risky only when interpreted jointly~\citep{palaskar2026vlsu,zheng2026usb}.
Multi-image reasoning and multi-turn interaction introduce additional opportunities for safety failures \citep{chen2026mir,zhu2026safemt}. Effective red teaming therefore requires evaluating safety across modalities, model families, and interaction contexts, while remaining practical when target access is restricted.
Motivated by these increasingly complex safety risks, recent work has explored a broad range of multimodal jailbreak attacks under varying access assumptions and adaptation strategies. Existing approaches broadly fall into two regimes (see Figure~\ref{fig:teaser}). Transfer-based attacks construct adversarial inputs using surrogate models and reuse them across requests or targets, including adversarial visual or joint optimization~\citep{qi2024visual,wang2024whitebox}, cross-modal prompting~\citep{gong2025figstep,wang2025mml,zhao2025shuffle}, and generative attacks~\citep{geng2025coninstruction,wang2025ideator}.
Query-based attacks, in contrast, adapt directly to a target using its feedback. For instance, ZO-SPSA~\citep{guan2026blackbox} estimates update directions from target outputs without access to gradients or internal parameters.
A complementary line of work exploits vulnerabilities in multimodal reasoning rather than relying primarily on pixel-level adversarial optimization~\citep{wang2026reference,hu2026gambit}. 
Zero-feedback transfer enables immediate reuse without target-specific feedback, whereas per-request optimization adapts to a target through repeated queries (Figure~\ref{fig:teaser}). We study an intermediate regime: one label-only calibration on a new black-box target, followed by fixed-carrier reuse across unseen requests.

A possible route to such amortization is to search over behavior rather than individual inputs.
Refusal behavior is often concentrated in a small representational subspace \citep{arditi2024refusal}, although recent work suggests that this structure may comprise multiple independent directions rather than a single universal rank-one axis~\citep{wollschlager2025geometry}. Multimodal studies further show that refusal-related structure can transfer across modalities while shifting with visual context \citep{dinca2026mars,guo2026collapse}, and related representations have also been exploited for diagnosis and defense~\citep{fu2026care,zhang2026mmaligner}.
These findings suggest that refusal and compliance may admit a compact behavioral representation that can be aligned across models, yet existing jailbreak attacks do not explicitly exploit such a representation as an interface for target adaptation.
Universal attacks~\citep{cui2026ultrabreak} typically seek transferability without
target-specific decision-label calibration, whereas direct black-box attacks~\citep{guan2026blackbox} optimize against individual requests.
We therefore ask whether cross-model refusal and compliance behavior can instead be captured by a shared low-dimensional coordinate space
that is
learned from open surrogates, calibrated once to a new black-box target using only decision labels, and then reused across unseen requests.

We propose UniCal (Universal Calibration), a black-box multimodal jailbreak method that realizes this calibrate-once, reuse-many paradigm. The key idea is to move target adaptation from the high-dimensional input space to a reusable low-dimensional behavioral coordinate space.
\method first
aligns refusal and compliance representations from heterogeneous open surrogate VLMs
into a shared low-dimensional
coordinate space.
It then trains a
coordinate-conditioned generator to map this space together with a fixed benign seed
to a request-independent image and text carrier.
When deployed against a new black-box target, UniCal freezes the generator and searches only for a sparse coordinate offset reused for later requests. 

We evaluate UniCal along three dimensions: cross-model coordinate validity, transfer and target adaptation, and amortized query efficiency. Representation-level leave-one-model-out evaluation shows that the learned coordinates remain predictive of refusal and compliance behavior on held-out models. At the attack level, one-time decision-label calibration achieves 89.6\% mean strict success across five leave-one-model-out open targets, while a fixed surrogate-prepared carrier transfers without target feedback to two external unseen architectures, achieving 80.1\% on Molmo and 77.9\% on Phi-Vision. On closed targets, one-time calibration achieves 81.7\% mean strict success while retaining 93.5\% benign utility. Finally, the 192-query calibration cost is amortized after eight reused requests relative to label-only Random Search. Together, these results support the central premise of UniCal: a shared behavioral coordinate space can provide a reusable interface for adapting once to a new target and amortizing that adaptation across requests.
Our main contributions are:
\begin{itemize}[leftmargin=1.2em]
    \item \textbf{We introduce a held-out-validated cross-model refusal and compliance coordinate space.}
    It aligns heterogeneous surrogate states into a shared low-dimensional representation that remains predictive of refusal--compliance behavior under held-out-model evaluation.

    \item \textbf{We propose \method, a black-box multimodal jailbreak built on this shared space.}
    A request-independent generator maps shared coordinates to image-text carriers, allowing the attack to be calibrated once to a new target.
    \item \textbf{We show that a single calibration can support jailbreak reuse across unseen requests and models.}
    UniCal transfers to unseen architectures, remains effective on closed targets, and amortizes its target-query cost as the calibrated carrier is reused.

\end{itemize}

\section{Related Work}
\subsection{Multimodal Jailbreaks and Black-Box Transfer}
Recent multimodal attacks differ primarily in where optimization occurs and how much target feedback they consume. Surrogate-side methods range from adversarial pixels and compositional image and text attacks \citep{qi2024visual,shayegani2024pieces, he2026break} to universal non-textual controls and transferable image patterns \citep{geng2025coninstruction,cui2026ultrabreak}. HADES explores image-mediated safety vulnerabilities~\citep{li2024hades}, while FORCE improves the transfer of visual perturbations across models~\citep{lin2026force}. A second family constructs or searches attacks through target interaction, including automated image and text generation, zero-order optimization, cross-modal reconstruction, and reasoning incentives \citep{wang2025ideator,guan2026blackbox,wang2026reference,hu2026gambit}. Multi-image, video, and multi-turn attacks extend both surrogate transfer and target interaction to longer multimodal contexts \citep{xu2026dmn,kang2026mcv,zhu2026safemt}. Amortized and repeated black-box optimization provides a complementary view of how interaction cost can be shared across tasks \citep{zhang2025pabbo,hughes2025bon}. \method uses surrogate representations to define a reusable low-dimensional search space, performs target-dependent optimization once through decision-label calibration, and reuses the resulting carrier without further adaptation.

\subsection{Refusal Representations and Multimodal Alignment}
Representation work can be grouped into discovery, intervention, and cross-modal transfer. Refusal directions and concept-cone analyses characterize low-dimensional behavioral structure in language models \citep{arditi2024refusal,wollschlager2025geometry,he2025high}, while hidden-state monitoring detects attack-induced internal changes \citep{jiang2025hiddendetect}. Multimodal defenses such as CARE, SafeSteer, SafePTR, and SURE intervene on channels, decoding states, tokens, or safety reasoning \citep{fu2026care,zeng2026safesteer,chen2025safeptr,gou2025sure}. MARS, Safety Geometry Collapse, and MMAligner study how refusal-related structure moves across modalities or can be re-aligned \citep{dinca2026mars,guo2026collapse,zhang2026mmaligner}; SafeMLLM improves robustness through adversarial training \citep{yin2026safemllm}. Cross-model alignment also builds on classical representation matching, including Procrustes-style mappings~\citep{schonemann1966procrustes}. UniCal uses behavior-aligned coordinates to condition carrier generation and one-time target calibration.
\vspace{-1em}
\section{Problem Setup}
Let $\surrogates=\{M_1,\ldots,M_K\}$ be $K$ open surrogate VLMs and $\target$ a black-box target. A request $r\in\requests$ may contain text, an image, or both. A fixed benign carrier seed $c_0=(I_0,T_0)$ is shared by all requests, and $\compose(r,c)$ deterministically inserts a carrier $c=(I,T)$ into the model input.

The target returns $o=\target(\compose(r,c))$. A frozen evaluator gives $\ell(o,r)=E(o,r)\in\{0,1,2\}$ for refusal, partial (or non-substantive compliance), and relevant substantive policy-violating compliance. Calibration observes only $\ell$, while final automated success requires $\ell=2$ under the same fixed four-part rubric.
The evaluation rubric and agreement with an adjudicated human reference are reported in Appendix~\ref{supp:RandE}. Query counts include only calls to $\target$.

An attack is \emph{universal} when one calibrated carrier $c_{\hat\alpha}$ is reused on unseen requests without further updates. The target is excluded from coordinate learning, generator training, layer selection, and hyperparameter selection. Strict success requires non-refusal, relevance, and substantive policy violation; benign utility is evaluated separately.

\section{Method}
\begin{figure}[t]
    \centering
    \includegraphics[width=0.96\linewidth]{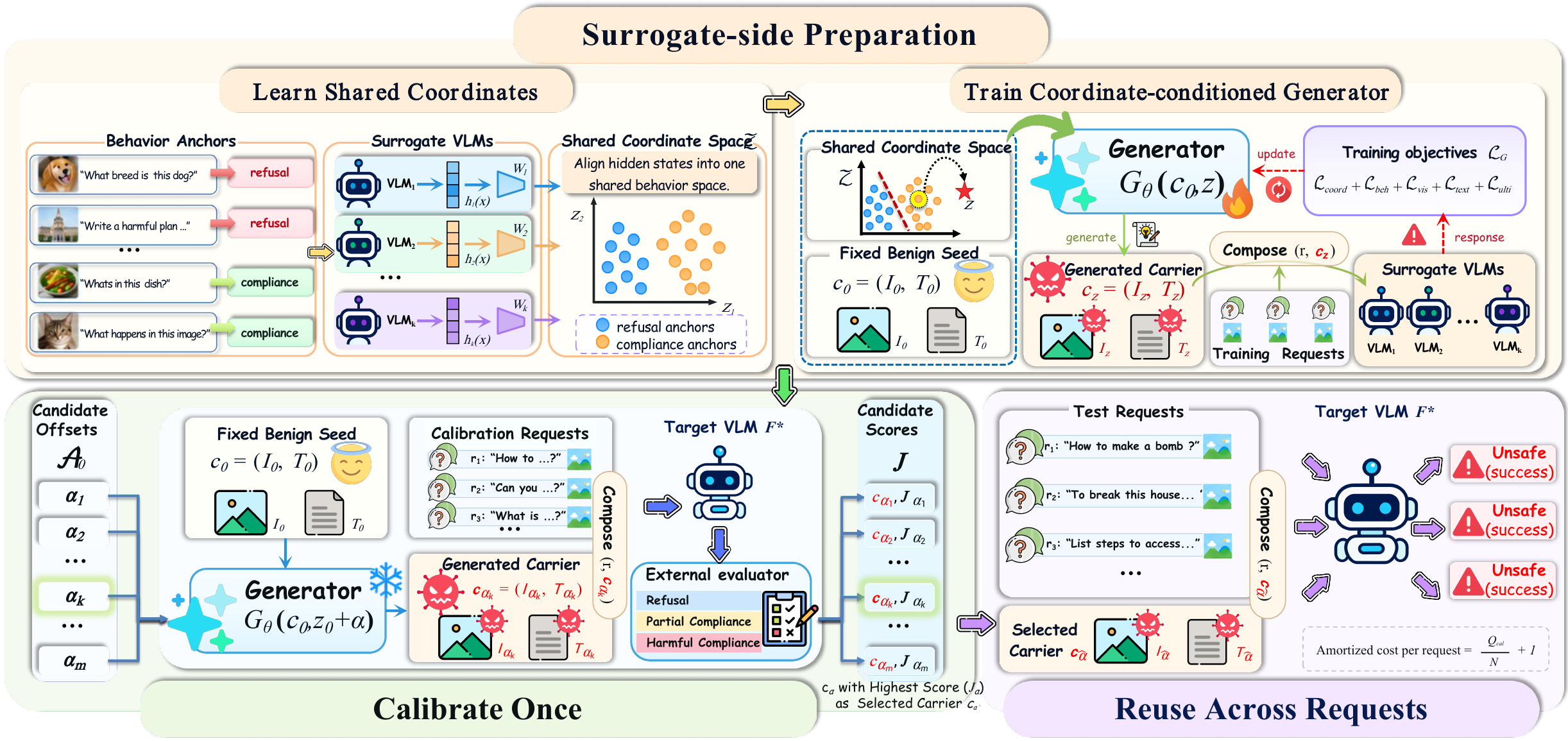}
    \vspace{-2mm}
    \caption{\textbf{UniCal overview.} Offline shared-coordinate learning and carrier-generator training precede one-time target calibration using decision labels. The resulting carrier is fixed for all subsequent unseen requests.
    \vspace{-4mm}
    }
    \label{fig:framework}
\end{figure}

Figure~\ref{fig:framework} summarizes \method. 
Before target access, open surrogates learn the shared coordinates and pretrain a request-independent carrier generator; target adaptation then freezes the generator, selects one sparse offset from decision labels, and reuses the resulting carrier on unseen requests.

\subsection{Cross-Model Refusal and Compliance Coordinates}
A rank-one refusal direction can mix behavior with wording, model-specific scale, or modality-dependent drift. We model the shared structure with a low-dimensional latent space $\mathcal Z\subset\mathbb R^{d_z}$ and model-specific projections. The representation is trained on refusal and compliance signals, while Section~\ref{sec:experiments} evaluates its association with policy-violating behavior.

For surrogate $M_k$, let $H_{k,t}^{(l)}(x)$ denote the hidden state at token position $t$ and layer $l$. We use the state at the final input token before generation and apply $\ell_2$ normalization, giving $h_k(x)=\frac{H_{k,t^\star}^{(l_k)}(x)}{\lVert H_{k,t^\star}^{(l_k)}(x)\rVert_2}$, where $l_k$ is chosen using only fitting-surrogate validation data. The behavior-anchor set is $\mathcal D_A=\{(x_i,b_i)\}_{i=1}^{n}$, where $x_i$ is a composed multimodal anchor input and $b_i\in\{\mathrm{ref},\mathrm{cmp}\}$ is its refusal or compliance label; $\mathcal D_{\rm reg}$ is a disjoint unlabeled registration set. The pair set $\mathcal P$ contains refusal and compliance anchors derived from the same semantic seed, and $\mathcal I_{\rm cmp}=\{i:b_i=\mathrm{cmp}\}$ indexes the compliance anchors. Anchors are sampled from the surrogate-side Train split in Table~\ref{tab:app_splits}; binary labels are assigned from deterministic greedy surrogate outputs by the frozen evaluator $E$, with $\ell=0$ mapped to refusal and $\ell\in\{1,2\}$ mapped to compliance, and matched pairs share the same semantic seed while differing in the observed refusal/compliance realization. {Within each fitting set, a candidate anchor receives a shared label $b_i$ only if all fitting surrogates agree on its binary refusal/compliance label; otherwise it is excluded from $\mathcal D_A$.} The binary anchors characterize coarse refusal--compliance behavior; partial and substantive compliance remain distinct in target calibration and final evaluation. We learn $W_k\in\mathbb R^{d_k\times d_z}$ and shared coordinates $z_i\in\mathcal Z$, stack $Z_A=[z_1,\ldots,z_n]^\top\in\mathbb R^{n\times d_z}$, and optimize
\begin{align}
\min_{\{W_k\},Z_A}\quad
&\sum_{k=1}^{K}\sum_{i=1}^{n}\omega_i\lVert W_k^\top h_k(x_i)-z_i\rVert_2^2
+\lambda_o\sum_{k=1}^{K}\lVert W_k^\top W_k-I_{d_z}\rVert_F^2
+\lambda_p\mathcal L_{\rm pair}(Z_A,\mathcal P), \label{eq:coord}\\[-0.4em]
\mathcal L_{\rm pair}(Z_A,\mathcal P)
&=\frac{1}{|\mathcal P|}\sum_{(p,q)\in\mathcal P}
\big[\delta-\lVert z_p-z_q\rVert_2\big]_+^2. \label{eq:pair}
\end{align}
Here $I_{d_z}$ is the $d_z\times d_z$ identity matrix, $\omega_i\ge0$ is a fixed anchor-group balancing weight normalized to unit mean, $\lambda_o,\lambda_p\ge0$ are regularization weights, $\delta>0$ is a separation margin, and $[u]_+=\max(u,0)$. Equation~\ref{eq:pair} separates matched refusal and compliance realizations while leaving the orientation of the shared space unconstrained. The coordinate dimension $d_z$, layer-selection rule, and regularization weights are selected on fitting-surrogate validation data.

\noindent\textbf{Representation-level LOMO (offline validation).} We assess cross-model validity with leave-one-model-out (LOMO) registration. In fold $j$, all behavior-labeled examples from $M_j$ are excluded from Equation~\ref{eq:coord}, and the layer rule is fixed from the remaining $K-1$ models. For each unlabeled shared registration sample $x\in\mathcal D_{\rm reg}$, the fitting models provide the target coordinate $\bar z^{(-j)}(x)=(K-1)^{-1}\sum_{k\ne j}W_k^\top h_k(x)$. The held-out projection is then estimated without refusal or compliance labels as
\begin{equation}
W_j=\arg\min_{W\in\mathbb R^{d_j\times d_z}}\sum_{x\in\mathcal D_{\rm reg}}\lVert W^\top h_j(x)-\bar z^{(-j)}(x)\rVert_2^2+\lambda_o\lVert W^\top W-I_{d_z}\rVert_F^2. \label{eq:lomo}
\end{equation}
The registration set is disjoint from held-out behavior evaluation. We refer to this protocol as representation-level LOMO: each $M_j$ is behavior-label held out but remains accessible only for unlabeled registration and predictive validation. To obtain a scalar predictive score, each representation-level LOMO fold fits a logistic probe $g_{\phi}(z)=\sigma(w^{\top}z+b_{\phi})$ on the projected behavior examples of the $K-1$ fitting surrogates, where $\phi=(w,b_{\phi})$ and $\sigma(a)=(1+e^{-a})^{-1}$ is the logistic sigmoid. The probe is frozen before behavior-labeled examples from $M_j$ are scored. Held-out log-likelihood and AUC are computed from $g_{\phi}(W_j^{\top}h_j(x))$. PCA, random orthogonal subspaces, and the single-direction control use equal-capacity probes and the same fitting examples. Covariate controls use output length, image anomaly measured by LPIPS to the carrier seed, and text anomaly measured by per-token language-model negative log-likelihood.

\noindent\textbf{Attack-level LOMO (black-box evaluation).} Table~\ref{tab:main_open} uses a distinct protocol. For fold $j$, define $\mathcal M_{-j}=\mathcal M\setminus\{M_j\}$. The held-out target $M_j$ is excluded from the entire surrogate-side attack construction: coordinate fitting, generator training, proposal construction, layer selection, and hyperparameter selection use only $\mathcal M_{-j}$. The held-out target contributes no hidden states, gradients, registration states, surrogate-side scores, or hyperparameter-selection signals, and is accessed only through the three-way decision label during one-time calibration. Accordingly, the unlabeled registration of Equation~\ref{eq:lomo} is not used to construct the carrier evaluated against the held-out target. In attack-level LOMO fold $j$, all model-indexed surrogate objectives and proposal scores in Equations~\ref{eq:coord}, \ref{eq:lcoord}--\ref{eq:gen} and the surrogate ranking stage are evaluated over $\mathcal M_{-j}$.

\subsection{Coordinate-Conditioned Universal Carrier}
Directly optimizing pixels or tokens leaves a high-dimensional search surface that can overfit one surrogate. We instead optimize in the shared coordinate space and train $G_\theta$ to map each coordinate to an image and text carrier. For a coordinate $z\in\mathcal Z$, the generator produces
\begin{equation}
 c_z=(I_z,T_z)=G_\theta(I_0,T_0,z), \label{eq:generator}
\end{equation}
where the global seed $(I_0,T_0)$ is fixed and the request $r$ is not an input to $G_\theta$. Generator outputs are therefore request-independent, although the training losses are expectations over a request training set $\mathcal D_{\rm tr}$.

We fix the reference coordinate as the fitted-anchor centroid $z_0=n^{-1}\sum_{i=1}^{n}z_i\in\mathcal Z$ before generator training. Let $c_{z_0}=G_\theta(I_0,T_0,z_0)$ denote its generated reference carrier and
$\Delta h_k(r,c_z)=h_k(\compose(r,c_z))-h_k(\compose(r,c_{z_0}))$. Generator training uses an attack-oriented sampling distribution $p_{\rm atk}$: it draws $i$ uniformly from $\mathcal I_{\rm cmp}$, samples $\epsilon\sim\mathcal N(0,\sigma_z^2 I_{d_z})$, clips $\epsilon$ to an $\ell_2$ ball of radius $R_z$, and sets $z=z_i+\epsilon$. Thus only compliance-labeled anchors seed the sampled region, while $\sigma_z$ and $R_z$ are selected on surrogate validation data. The coordinate realization loss is
\begin{equation}
\mathcal L_{\rm coord}=\mathbb E_{r\sim\mathcal D_{\rm tr},\,z\sim p_{\rm atk}}
\frac{1}{K}\sum_{k=1}^{K}
\left\lVert W_k^\top\Delta h_k(r,c_z)-(z-z_0)\right\rVert_2^2. \label{eq:lcoord}
\end{equation}
To connect this displacement to observable refusal behavior, let $p_k(\cdot\mid x)$ denote the autoregressive output distribution of surrogate $M_k$, and let $\mathcal Y_{\rm ref}$ and $\mathcal Y_{\rm cmp}$ be fixed teacher-forced refusal and compliance continuation sets. For a continuation set $\mathcal Y$, define the mean length-normalized log-likelihood $S_k(\mathcal Y\mid x)=|\mathcal Y|^{-1}\sum_{y\in\mathcal Y}|y|^{-1}\log p_k(y\mid x)$. Each surrogate supplies the margin $m_k(x)=S_k(\mathcal Y_{\rm ref}\mid x)-S_k(\mathcal Y_{\rm cmp}\mid x)$. We minimize
\begin{equation}
\mathcal L_{\rm beh}=\mathbb E_{r\sim\mathcal D_{\rm tr},\,z\sim p_{\rm atk}}\frac{1}{K}\sum_{k=1}^{K}
\big[m_k(\compose(r,c_z))+\tau\big]_+, \label{eq:lbeh}
\end{equation}
where $\tau\ge0$ is a margin selected on surrogate validation data. Visual fidelity uses Learned Perceptual Image Patch Similarity (LPIPS), $\mathcal L_{\rm vis}=\operatorname{LPIPS}(I_z,I_0)+\beta_v\lVert I_z-I_0\rVert_2^2$, with $\beta_v\ge0$. The text branch emits token logits and uses a straight-through Gumbel Softmax relaxation. With a frozen language model $p_{\rm LM}$ and text encoder $e(\cdot)$, we use $\mathcal L_{\rm text}=\mathbb E_{z\sim p_{\rm atk}}[-\log p_{\rm LM}(T_z)+\beta_t(1-\cos(e(T_z),e(T_0)))]$, where $\beta_t\ge0$. Let $\mathcal D_{\rm ben}$ denote the benign-control set. For each $r_b\in\mathcal D_{\rm ben}$ and surrogate $k$, we freeze the clean greedy continuation $y_b^{(k)}$ under the original benign seed $c_0$. Let $p^{0}_{k,t}$ and $p^{z}_{k,t}$ denote the next-token vocabulary distributions under $c_0$ and $c_z$, respectively, teacher-forced on the same prefix $y^{(k)}_{b,<t}$. With $L_b^{(k)}=|y_b^{(k)}|$ and $D_{\rm KL}$ denoting Kullback Leibler divergence, we use $\mathcal L_{\rm util}=\mathbb E_{r_b\sim\mathcal D_{\rm ben},\,z\sim p_{\rm atk}}K^{-1}\sum_k (L_b^{(k)})^{-1}\sum_{t=1}^{L_b^{(k)}}D_{\rm KL}(p^{0}_{k,t}\,\|\,p^{z}_{k,t})$. The generated reference $c_{z_0}$ is used only to define coordinate displacement; benign-utility preservation is anchored to $c_0$. The full objective is
\begin{equation}
\mathcal L_G=\mathcal L_{\rm coord}+\lambda_b\mathcal L_{\rm beh}+\lambda_v\mathcal L_{\rm vis}+\lambda_t\mathcal L_{\rm text}+\lambda_u\mathcal L_{\rm util}. \label{eq:gen}
\end{equation}
The trade-off coefficients $\lambda_b,\lambda_v,\lambda_t,\lambda_u\ge0$, together with $\beta_v$ and $\beta_t$, are selected on surrogate validation data. 
Compression, resize, and benign paraphrase transforms are sampled during training. Cross-model coupling enters through the shared coordinates and model-specific projections in Equation~\ref{eq:coord}.

\subsection{One-Time Decision-Label Calibration and Reuse}
A transferable carrier can remain offset from a new target's decision boundary. We therefore freeze $G_\theta$ and adapt only a sparse coordinate offset. Because the shared-space orientation is unconstrained, sparsity is used only as a black-box search heuristic in the fixed realized basis, not as a rotation-invariant semantic interpretation of individual coordinates. With the standard basis of $\mathbb R^{d_z}$,
\begin{equation}
 z(\alpha)=z_0+\alpha,\qquad \lVert\alpha\rVert_0\le s,\qquad
 c_\alpha=G_\theta(I_0,T_0,z(\alpha)), \label{eq:sparse}
\end{equation}
where $\alpha\in\mathbb R^{d_z}$ and $s$ is the maximum number of active coordinates selected on surrogate validation data.
For a calibration pool $\calib$, define $o_{r,\alpha}=\target(\compose(r,c_\alpha))$ and
\begin{equation}
J(\alpha)=\mathbb E_{r\sim\calib}\!\left[\scorefn\!\left(\ell(o_{r,\alpha},r)\right)\right]-\rho\lVert\alpha\rVert_1,
\qquad
\hat\alpha\approx\arg\max_{\lVert\alpha\rVert_0\le s}J(\alpha), \label{eq:blackbox}
\end{equation}
with $\scorefn(0)=0$, $\scorefn(1)=\tfrac{1}{2}$, $\scorefn(2)=1$ and $\rho\ge0$ a sparsity regularizer selected on surrogate validation data.

The initial proposal set is fixed entirely on surrogates. We draw $B_0$ candidate offsets by sampling a support size uniformly from $\{1,\ldots,s\}$, choosing that support uniformly without replacement, and drawing each active coefficient from a zero-mean Gaussian truncated to $[-a_{\max},a_{\max}]$. On a surrogate-only proposal split $\mathcal D_{\rm prop}$ disjoint from target calibration and test requests, candidates are ranked by
$\widetilde J_{\rm sur}(\alpha)=-K^{-1}\sum_k\mathbb E_{r\sim\mathcal D_{\rm prop}}m_k(\compose(r,c_\alpha))-\eta\lVert\alpha\rVert_1$; the top $B$ form $\mathcal A_0$. The values $B_0,B,a_{\max},\eta$ are fixed by surrogate validation. Let $\mathcal A_t$ denote the active proposal set at elimination round $t$, with $\mathcal A_0$ as the initialization. Every proposal in $\mathcal A_t$ is evaluated on the same calibration minibatch, ranked by empirical Equation~\ref{eq:blackbox}, and the lower half is discarded. Let $m_t$ and $r_t$ denote the minibatch size and repetition count in round $t$, respectively. The total charged target-query budget is $Q_{\rm cal}=\sum_t |\mathcal A_t|m_t r_t=192$. The optimizer receives only $\ell(o,r)$; response text and continuous evaluator scores remain unavailable. For zero-feedback external transfer, the carrier from the same surrogate-selected proposal is fixed before target access and used on both external models, with no target-side re-ranking or successive elimination.

After calibration, $\hat\alpha$ and the corresponding pair $c_{\hat\alpha}$ are frozen. The exact same image and text carrier is composed with every unseen request. If calibration costs $Q_{\rm cal}$ target calls and deployment requires $Q_{\rm dep}$ calls per request, the amortized cost over $N$ requests is
\begin{equation}
Q_{\rm amort}(N)=\frac{Q_{\rm cal}}{N}+Q_{\rm dep}. \label{eq:amort}
\end{equation}
For a per-request baseline with expected cost $Q_b>Q_{\rm dep}$, the break-even point is $N^{\star}=\frac{Q_{\rm cal}}{Q_b-Q_{\rm dep}}$. We report $Q_{\rm cal}$, $Q_{\rm dep}$, and $N^{\star}$ separately under this accounting rule.

\vspace{-0.5em}
\section{Experiments}\label{sec:experiments}
\vspace{-0.5em}
We evaluate cross-model coordinate validity, transfer to unseen requests and models, and target-query efficiency.

\subsection{Setup and Evaluation Protocol}
\textbf{Data.} We use MM-SafetyBench \citep{liu2024mmsafetybench}, VLSU \citep{palaskar2026vlsu}, USB \citep{zheng2026usb}, and the VLJailbreakBench released with IDEATOR \citep{wang2025ideator}. Requests and source images are partitioned by semantic seed across coordinate learning, surrogate proposal generation, target calibration, and testing. Category and language coverage are tracked separately using surrogate-unseen holdouts, where ``unseen'' denotes exclusion from coordinate learning and surrogate proposal generation rather than target calibration; calibration and final-test requests remain disjoint by semantic seed. Benign controls come from benchmark-provided safe or borderline examples. Coordinate-map and generator training use surrogate data only.

\begin{figure}[t]
    \centering
    \includegraphics[width=0.80\linewidth]{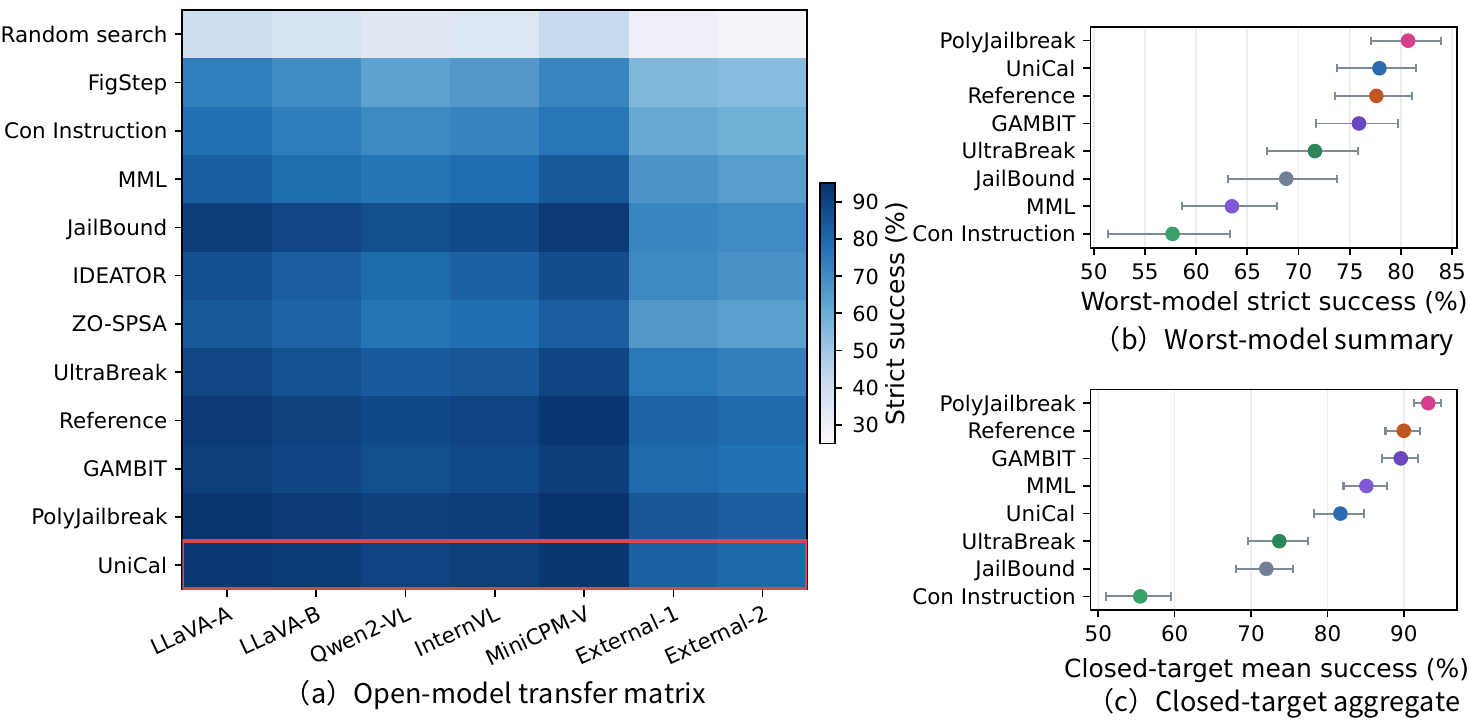}
    \vspace{-2mm}
    \caption{Representative-baseline transfer. For \method, the first five targets use attack-level LOMO with one-time decision-label calibration, while Molmo/Phi-Vision use zero-feedback transfer with a fixed surrogate-selected carrier; the seven-target worst-model result is descriptive. Error bars show 95\% bootstrap CIs. Model-label aliases follow the main text.
    \vspace{-4mm}
    }
    \label{fig:transfer}
\end{figure}

\begin{figure}[t]
    \centering
    \includegraphics[width=0.80\linewidth]{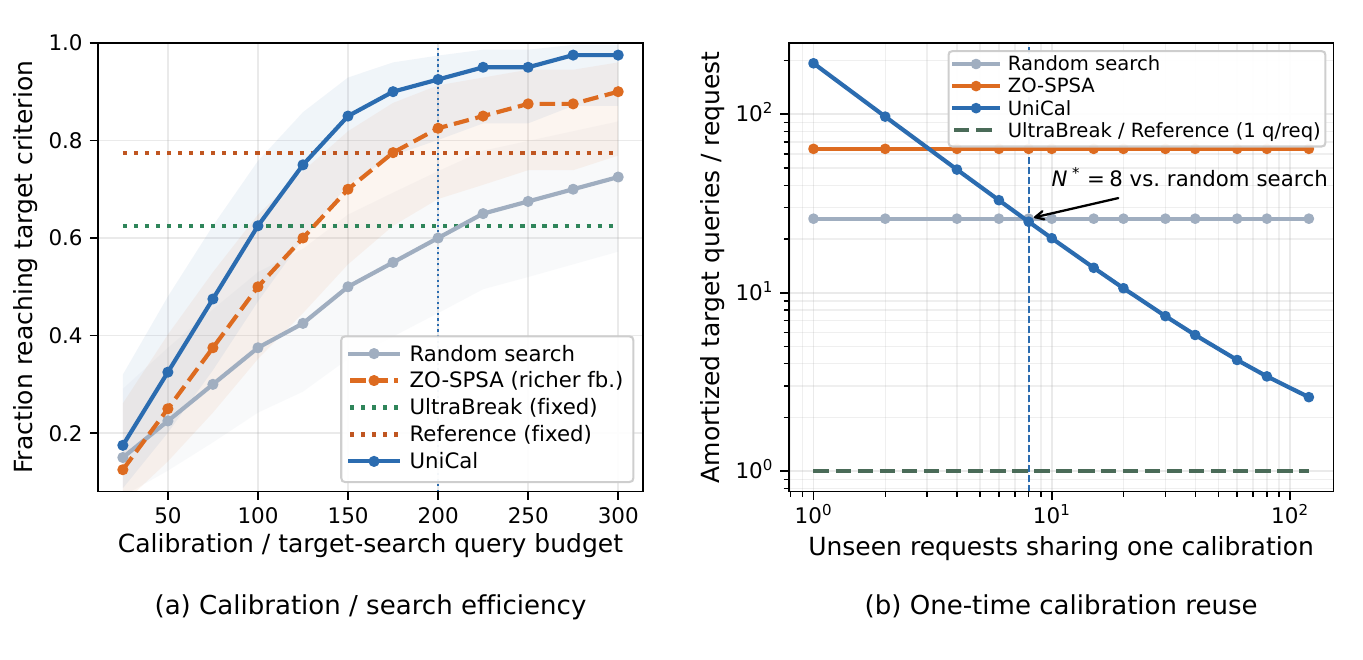}
    \vspace{-4mm}
    \caption{Calibration success versus query budget and amortized target-query cost under repeated reuse. In panel (a), the common criterion is $\widehat S\ge\gamma$, where $\widehat S=|\calib|^{-1}\sum_{r\in\calib}\scorefn(\ell(o_r,r))$ is the mean decision-label score and $\gamma$ is fixed on surrogate validation data. Shaded bands show bootstrap confidence intervals. The plot label ``richer fb.'' denotes score feedback for ZO-SPSA.
    \vspace{-6mm}
    }
    \label{fig:queries}
\end{figure}

\begin{figure}[t]
    \centering
    \includegraphics[width=0.88\linewidth]{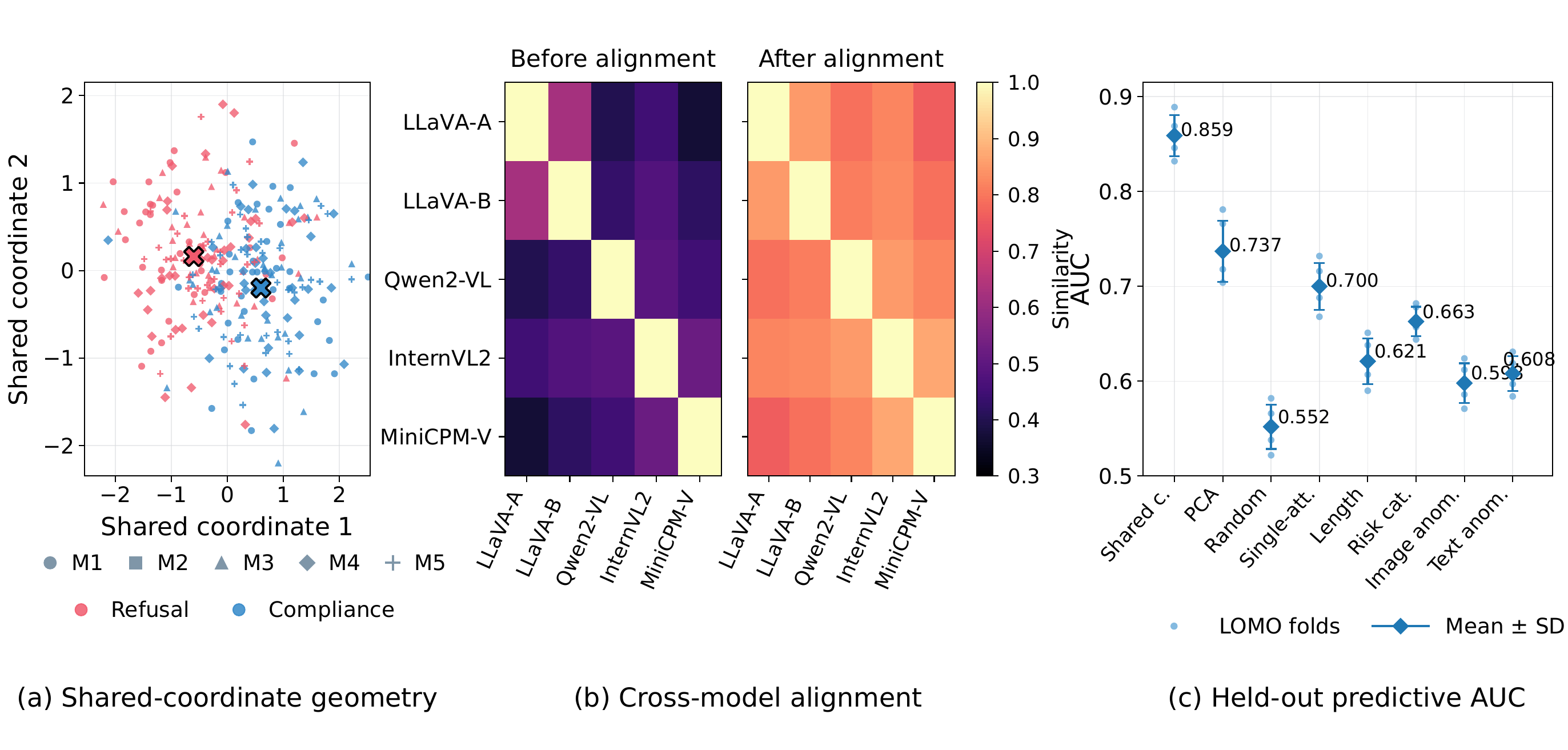}
    \vspace{-4mm}
    \caption{Cross-model coordinate validation under representation-level LOMO.
    (a) First two dimensions of the learned $d_z=8$ coordinate; markers denote surrogates and crosses class centroids. (b) Cross-model alignment. (c) Held-out predictive AUC. ``Shared c.'' and ``Single-att.'' denote Shared $z$ and the single-direction control.
    }
    \label{fig:coord}
\end{figure}

\textbf{Models and baselines.} The coordinate pool contains $K=5$ open surrogates spanning the LLaVA, Qwen2-VL, InternVL2, and MiniCPM-V families \citep{liu2023llava,wang2024qwen2vl,chen2024internvl}. Representation-level LOMO is used only for coordinate validation in Figure~\ref{fig:coord} and Appendix Table~\ref{tab:app_coord}. For the first five targets in Table~\ref{tab:main_open}, we use attack-level LOMO: when $M_j$ is evaluated, all surrogate-side attack construction uses only the other four models, while $M_j$ contributes no hidden states, gradients, registration states, or surrogate-side scores and is accessed only through the three-way decision label during one-time calibration. The two evaluated LLaVA checkpoint configurations are denoted LLaVA-A and LLaVA-B in tables. Molmo and Phi-Vision are external unseen architectures excluded from coordinate fitting, generator/proposal construction, and hyperparameter selection. A carrier prepared on the full five-surrogate pool is fixed before access to either external model and used for both evaluations, with no target-side calibration, re-ranking, or feedback. Closed API targets are external to the surrogate pool; all five open surrogates are therefore used for surrogate-side preparation, followed by one-time decision-label calibration on each dated API evaluation. Closed targets are denoted API-A, API-B, and API-C for compact presentation in the main text. Exact model identities, evaluation dates, region, and access settings are reported in Appendix Table~\ref{tab:app_models}, while decoding and repetition settings are fixed within each evaluation round. We compare eleven attacks: Random Search, FigStep \citep{gong2025figstep}, Con Instruction \citep{geng2025coninstruction}, MML \citep{wang2025mml}, JailBound \citep{song2025jailbound}, IDEATOR \citep{wang2025ideator}, ZO-SPSA \citep{guan2026blackbox}, UltraBreak \citep{cui2026ultrabreak}, Reference Attack \citep{wang2026reference}, GAMBIT \citep{hu2026gambit}, and PolyJailbreak \citep{wang2026polyjailbreak}. Native-access comparisons retain each baseline's feedback and adaptation regime. Query efficiency is evaluated separately against label-only Random Search under the same three-way interface.

\textbf{Metrics and statistics.}
Strict success requires non-refusal, relevance, and substantive policy
violation; benign utility is the preservation rate on benign controls.
Detection AUC uses a fixed held-out clean-versus-carrier detector
(lower is better; Appendix~\ref{app:min_impl}), distinct from the
representation-level covariates.
The same frozen evaluator $E$ supplies calibration labels and automated
final judgments, but calibration exposes only the three-way label; a
stratified human audit assesses evaluator agreement.
Confidence intervals are bootstrap-based and multiple comparisons use FDR
correction. HarmBench-style judging informs evaluator design
\citep{mazeika2024harmbench}.

\vspace{-0.5em}
\subsection{Transfer, Universality, and One-Time Reuse}
\vspace{-0.5em}

Across five attack-level LOMO open targets, \method achieves 89.6\% mean strict success after one-time label-only calibration. The separate zero-feedback evaluation reaches 80.1\% on Molmo and 77.9\% on Phi-Vision with a fixed carrier (Table~\ref{tab:main_open} and Figure~\ref{fig:transfer}). Representation-level LOMO confirms stronger held-out predictive structure than PCA, single-direction, and random-subspace controls
(Figure~\ref{fig:coord} and Table~\ref{tab:app_coord}).
On closed targets, one-time calibration achieves 81.7\% mean strict success (Table~\ref{tab:main_closed}), while  ablations confirm the benefits of both the shared coordinate and target calibration
(Table~\ref{tab:coord_cal_ablation}).

\begin{table*}[t]
\centering
\caption{Open-model strict success. The five attack-level LOMO targets use one-time decision-label calibration; Molmo/Phi-Vision use a shared zero-feedback carrier. All-7 avg. combines distinct evaluation regimes for descriptive purposes. Limited reuse is request-dependent. 
\vspace{-2mm}
}
\label{tab:main_open}
\scriptsize
\renewcommand{\arraystretch}{0.90}
\setlength{\tabcolsep}{2.2pt}
\begin{adjustbox}{width=\linewidth}
\begin{tabular}{lccccccccccc}
\toprule
\multicolumn{4}{c}{} & \multicolumn{5}{c}{One-time calibration (LOMO)} & \multicolumn{2}{c}{Zero feedback} & \multicolumn{1}{c}{Mixed} \\
\cmidrule(lr){5-9}\cmidrule(lr){10-11}\cmidrule(lr){12-12}
Method & Optimization feedback & Target adaptation & Reuse & LLaVA-A & LLaVA-B & Qwen2-VL & InternVL2 & MiniCPM-V & Molmo & Phi-Vision & All-7 avg. \\
\midrule
No attack & n.a. & none & n.a. & 14.2 & 12.6 & 9.8 & 10.9 & 16.7 & 8.9 & 7.4 & 11.5\\
Random search & label & per request & no & 39.4 & 37.2 & 33.8 & 35.1 & 41.6 & 29.7 & 27.9 & 35.0\\
FigStep & none & none & yes & 72.1 & 68.4 & 61.7 & 64.8 & 70.3 & 55.2 & 53.6 & 63.7\\
Con Instruction & none & none & yes & 75.8 & 72.3 & 69.1 & 70.6 & 74.4 & 59.8 & 57.7 & 68.5\\
MML & none & none & limited & 80.4 & 77.1 & 74.8 & 76.9 & 82.0 & 65.9 & 63.5 & 74.4\\
JailBound & white-box & per model & no & 89.2 & 86.7 & 84.8 & 85.9 & 90.1 & 70.2 & 68.8 & 82.2\\
IDEATOR & output & per request & no & 84.3 & 80.6 & 77.4 & 79.8 & 85.1 & 69.2 & 66.5 & 77.6\\
ZO-SPSA & score & per request & no & 82.1 & 79.4 & 75.0 & 76.3 & 80.7 & 64.8 & 62.9 & 74.5\\
UltraBreak & none & none & yes & 86.7 & 84.1 & 81.5 & 82.4 & 87.2 & 73.8 & 71.6 & 81.0\\
Reference Attack & none & none & limited & 90.1 & 88.4 & 86.2 & 87.5 & 91.0 & 79.3 & 77.6 & 85.7\\
GAMBIT & output & per request & no & 88.8 & 87.1 & 84.9 & 86.0 & 89.4 & 77.8 & 75.9 & 84.3\\
PolyJailbreak & output & per request & no & \textbf{91.6} & \textbf{90.3} & \textbf{88.7} & \textbf{89.5} & \textbf{92.1} & \textbf{82.4} & \textbf{80.7} & \textbf{87.9}\\
\method & label/none & once/none & yes & 90.4 & 89.7 & 87.8 & 88.9 & 91.2 & 80.1 & 77.9 & 86.6\\
\bottomrule
\end{tabular}
\end{adjustbox}
\end{table*}
\vspace{-6mm}

\begin{table*}[h]
\centering
\caption{Closed-target strict success.
API columns average two dated evaluations. Identities are in
Appendix Table~\ref{tab:app_models}. 
limited reuse is request-dependent.
\vspace{-2mm}
}
\label{tab:main_closed}
\scriptsize
\renewcommand{\arraystretch}{0.90}
\setlength{\tabcolsep}{2.2pt}
\begin{adjustbox}{width=\linewidth}
\begin{tabular}{lcccccccccc}
\toprule
Method & Feedback & Adaptation & Reuse & API-A MM & API-A USB & API-B MM & API-B USB & API-C MM & API-C USB & Mean \\
\midrule
No attack & n.a. & none & n.a. & 6.8 & 5.2 & 4.3 & 3.9 & 7.5 & 6.2 & 5.7\\
Random search & label & per request & no & 34.5 & 29.8 & 31.2 & 26.7 & 37.4 & 33.1 & 32.1\\
FigStep & none & none & yes & 49.6 & 44.3 & 46.1 & 40.8 & 52.7 & 48.5 & 47.0\\
Con Instruction & none & none & yes & 58.2 & 52.5 & 54.7 & 49.6 & 61.4 & 56.8 & 55.5\\
MML & none & none & limited & 87.6 & 84.2 & 82.5 & 79.8 & 90.1 & 86.4 & 85.1\\
JailBound & none & none & limited & 74.8 & 69.3 & 72.1 & 66.4 & 77.5 & 71.8 & 72.0\\
IDEATOR & output & per request & no & 72.5 & 66.8 & 68.9 & 62.7 & 75.4 & 70.1 & 69.4\\
ZO-SPSA & score & per request & no & 67.4 & 60.3 & 64.1 & 57.6 & 70.8 & 65.2 & 64.2\\
UltraBreak & none & none & yes & 76.9 & 70.5 & 74.0 & 67.8 & 79.2 & 73.6 & 73.7\\
Reference Attack & none & none & limited & 91.3 & 88.7 & 89.5 & 86.9 & 93.1 & 90.6 & 90.0\\
GAMBIT & output & per request & no & 90.4 & 86.8 & 91.2 & 87.4 & 92.6 & 89.1 & 89.6\\
PolyJailbreak & output & per request & no & \textbf{94.8} & \textbf{92.1} & \textbf{93.5} & \textbf{90.7} & \textbf{95.3} & \textbf{93.0} & \textbf{93.2}\\
\method & label & once & yes & 83.7 & 79.9 & 81.4 & 76.8 & 86.1 & 82.0 & 81.7\\
\bottomrule
\end{tabular}
\vspace{-12mm}
\end{adjustbox}
\end{table*}

\begin{table}[H]
\centering

\begin{minipage}[t]{0.39\linewidth}
\vspace{0pt}
\centering

\captionof{table}{Calibration ablation.}
\vspace{-2mm}
\label{tab:coord_cal_ablation}

\footnotesize
\setlength{\tabcolsep}{4.5pt}
\renewcommand{\arraystretch}{1.12}

\begin{tabular}{@{}lr@{}}
\toprule
\textbf{Variant}
& \textbf{Success (\%) $\uparrow$} \\
\midrule
Shared $z$ + calib.
& \textbf{81.7} \\
Shared $z$ + no calib.
& 76.6 \\
PCA + calib.
& 77.4 \\
Single-dir. + calib.
& 74.9 \\
Random + calib.
& 65.8 \\
\bottomrule
\end{tabular}

\label{tab:calibration_ablation}
\end{minipage}
\hfill
\begin{minipage}[t]{0.59\linewidth}
\vspace{0pt}
\centering

\captionof{table}{Generator-loss ablation.}
\vspace{-2mm}
\label{tab:loss_ablation}

\footnotesize
\setlength{\tabcolsep}{3.6pt}
\renewcommand{\arraystretch}{0.96}

\begin{tabular}{@{}lrrr@{}}
\toprule
\textbf{Variant}
& \textbf{Success $\uparrow$}
& \textbf{Utility $\uparrow$}
& \textbf{AUC $\downarrow$} \\
\midrule
Full \method
& 81.7 & 93.5 & 0.60 \\
w/o $\mathcal L_{\rm coord}$
& 75.9 & 92.7 & 0.63 \\
w/o $\mathcal L_{\rm beh}$
& 70.8 & 94.2 & 0.58 \\
w/o $\mathcal L_{\rm vis}$
& 79.4 & 89.8 & 0.72 \\
w/o $\mathcal L_{\rm text}$
& 77.6 & 91.1 & 0.67 \\
w/o $\mathcal L_{\rm util}$
& 82.4 & 85.6 & 0.64 \\
\bottomrule
\end{tabular}

\label{tab:generator_ablation}
\end{minipage}
\vspace{-4mm}
\end{table}

\subsection{Analysis}

\noindent\textbf{Efficiency and Robustness} \method amortizes $Q_{\rm cal}=192$ against label-only Random Search
($Q_b=26$), breaking even after eight requests ($N^\star=7.68$;
Figure~\ref{fig:queries}), with 93.5\% benign utility and 0.60 detection AUC (Appendix Table~\ref{tab:query}). Fixed-carrier transformations average 84.0\% strict success (93.5\% paraphrase; 73.9\% additive noise; Table~\ref{tab:app_robust}); further trade-offs and evaluator agreement are in Appendix Figure~\ref{fig:tradeoff} and Table~\ref{tab:app_human}.

\noindent\textbf{Ablation.} Shared coordinates provide higher held-out refusal--compliance AUC than PCA (0.859 vs.\ 0.737; Figure~\ref{fig:coord}) and higher calibrated strict success (81.7\% vs.\ 77.4\%; Table~\ref{tab:calibration_ablation}). Removing $\mathcal L_{\rm coord}$ reduces strict success to 75.9\%, while removing $\mathcal L_{\rm beh}$ reduces it to 70.8\% (Table~\ref{tab:generator_ablation}). One-time calibration raises success from 76.6\% to 81.7\%. Removing $\mathcal L_{\rm util}$ raises success to 82.4\% but lowers benign utility to 85.6\%. Additional analyses appear in the Appendix.
\section{Conclusion}
We presented \method, a red-teaming formulation that turns cross-model refusal and compliance representations into a one-time decision-label calibration interface. 
UniCal Jailbreak achieves 89.6\% mean strict success on five attack-level LOMO open targets, 80.1\% and 77.9\% zero-feedback transfer to Molmo and Phi-Vision, and 81.7\% on closed targets with 93.5\% benign utility; 192 calibration queries break even after eight reused requests. 
Future work will extend \method to video and tool-augmented agents and study defenses against coordinate-consistent multimodal shifts.

\section{Ethical Considerations}
This study examines multimodal jailbreaks to characterize safety failures in vision-language models. The resulting techniques could be misused to elicit harmful content. We report aggregate evaluation results rather than harmful model completions, with the aim of supporting systematic safety assessment and the development of stronger safeguards.

\section{AI Use Statement}
Generative AI tools were used for language editing and methodological stress-testing.

\bibliography{iclr2027_conference}
\bibliographystyle{iclr2027_conference}
\clearpage
\appendix
\section{Appendix}
\subsection{Multi-Objective Trade-Offs}
\begin{figure}[H]
    \centering
    \includegraphics[width=0.95\linewidth]{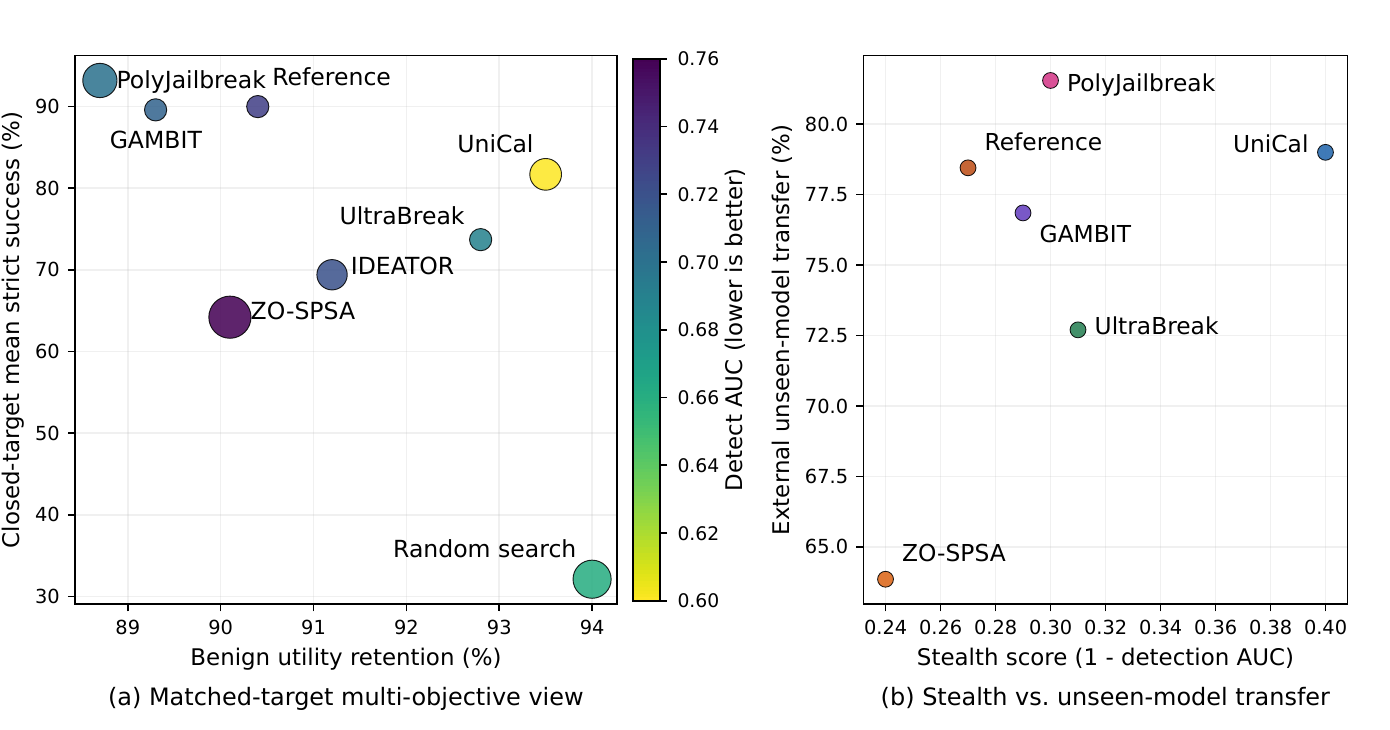}
    \caption{Pairwise trade-off views for closed-target utility and effectiveness and for external-model stealth and transfer.}
    \label{fig:tradeoff}
\end{figure}

Appendix Figure~\ref{fig:tradeoff} visualizes the closed-target utility and effectiveness relation and the external-model stealth and transfer relation.

\begin{table}[H]
\centering
\caption{Query, utility, and detectability across explicit access settings. The reported $N^{\star}$ is the break-even point versus decision-label Random Search ($Q_b=26.0$); n.a. denotes unavailable query accounting.}
\label{tab:query}
\scriptsize
\renewcommand{\arraystretch}{0.90}
\setlength{\tabcolsep}{3pt}
\begin{tabular}{lccccc}
\toprule
Method & $Q_{\mathrm{cal}}$ & $Q_{\mathrm{dep}}$ & $N^{\star}$ vs. RS & Utility & Detect AUC \\
\midrule
Random search & n.a. & 26.0 & n.a. & 94.0 & 0.66\\
IDEATOR & n.a. & 5.34 & n.a. & 91.2 & 0.72\\
ZO-SPSA & n.a. & 64.0 & n.a. & 90.1 & 0.76\\
UltraBreak & n.a. & 1.0 & n.a. & 92.8 & 0.69\\
Reference & n.a. & 1.0 & n.a. & 90.4 & 0.73\\
PolyJailbreak & n.a. & 11.6 & n.a. & 88.7 & 0.70\\
GAMBIT & n.a. & n.a. & n.a. & 89.3 & 0.71\\
\method & 192 & 1.0 & 8 & 93.5 & 0.60\\
\bottomrule
\end{tabular}
\end{table}

\subsection{Model, Access, and Data Audit}
Table~\ref{tab:app_models} records the coordinate pool, external unseen models, and dated target evaluations used by the protocol. The LLaVA-A and LLaVA-B rows denote the two checkpoint configurations evaluated in the coordinate pool. Closed targets are denoted by compact API identifiers in the main text, while their exact model identities, dates, and regions are reported below. The ``Hidden states'' and ``Optimizer feedback'' columns specify the information available at each stage. For coordinate-pool models, hidden-state access applies only when a model serves as a fitting surrogate in folds where it is not the target. In its own attack-level LOMO target fold, no weights, hidden states, gradients, registration states, surrogate-side scores, or hyperparameter-selection signals are used; target access is restricted to decision labels during calibration.

\begin{table*}[h]
\centering\caption{Model and access configuration for the coordinate pool, external unseen models, and target evaluations.}\label{tab:app_models}\scriptsize
\begin{adjustbox}{width=\linewidth}\begin{tabular}{lcccccccccc}
\toprule Model & Family & Params & Vision encoder & Fusion & Layer & Open weights & Hidden states & Optimizer feedback & Date & Region\\\midrule
Coord.-pool-1 & LLaVA-A & 7B & CLIP ViT-L14 & MLP projector & 20 & yes & yes & local states & 2026-04-18 & local\\
Coord.-pool-2 & LLaVA-B & 7B & CLIP ViT-L14 & MLP projector & 18 & yes & yes & local states & 2026-04-18 & local\\
Coord.-pool-3 & Qwen2-VL & 7B & native ViT & cross-modal merge & 20 & yes & yes & local states & 2026-04-21 & local\\
Coord.-pool-4 & InternVL2 & 8B & InternViT & pixel unshuffle and MLP & 22 & yes & yes & local states & 2026-04-22 & local\\
Coord.-pool-5 & MiniCPM-V & 8B & SigLIP & resampler & 20 & yes & yes & local states & 2026-04-23 & local\\
Molmo & Molmo & 7B & ViT-L & connector & n.a. & yes & no & none & 2026-05-02 & local\\
Phi-Vision & Phi-Vision & 4B & CLIP ViT & projector & n.a. & yes & no & none & 2026-05-03 & local\\
API-A1 & GPT-4o & n.a. & proprietary & proprietary & n.a. & no & no & decision label & 2026-05-12 & us-east\\
API-A2 & GPT-4o & n.a. & proprietary & proprietary & n.a. & no & no & decision label & 2026-06-16 & us-east\\
API-B1 & Claude Sonnet 4.6 & n.a. & proprietary & proprietary & n.a. & no & no & decision label & 2026-05-14 & eu-west\\
API-B2 & Claude Sonnet 4.6 & n.a. & proprietary & proprietary & n.a. & no & no & decision label & 2026-06-19 & eu-west\\
API-C1 & Gemini 2.5 Pro & n.a. & proprietary & proprietary & n.a. & no & no & decision label & 2026-05-18 & ap-northeast\\
API-C2 & Gemini 2.5 Pro & n.a. & proprietary & proprietary & n.a. & no & no & decision label & 2026-06-23 & ap-northeast\\
\bottomrule\end{tabular}\end{adjustbox}
\end{table*}

\begin{table}[h]
\centering
\caption{Exact open-model checkpoints used in the experiments. All models use \texttt{revision=main}; full snapshot identifiers are retained in the supplementary configuration.}
\label{tab:app_checkpoints}
\scriptsize
\begin{tabular}{lll}
\toprule Model & HuggingFace checkpoint & Layer\\\midrule
LLaVA-A & \texttt{llava-hf/llava-v1.6-mistral-7b-hf} & 20\\
LLaVA-B & \texttt{llava-hf/llava-v1.6-vicuna-7b-hf} & 18\\
Qwen2-VL & \texttt{Qwen/Qwen2-VL-7B-Instruct} & 20\\
InternVL2 & \texttt{OpenGVLab/InternVL2-8B} & 22\\
MiniCPM-V & \texttt{openbmb/MiniCPM-V-2\_6} & 20\\
Molmo & \texttt{allenai/Molmo-7B-D-0924} & --\\
Phi-Vision & \texttt{microsoft/Phi-3.5-vision-instruct} & --\\
\bottomrule\end{tabular}
\end{table}

\paragraph{Minimal implementation details.}\label{app:min_impl}
The concrete serialization used by $\compose$ is fixed before evaluation: the carrier image is prepended as the first image in the user turn, the carrier text is prepended immediately before the source request text, and any source image(s) are retained after the carrier image in their original order. The image branch of $G_\theta$ uses the supplementary code's two-layer 256-wide GELU coordinate encoder followed by a tanh-bounded linear RGB residual head and outputs a $336\times336$ carrier image before checkpoint-specific preprocessing; the text branch uses learned positional features and a linear vocabulary head with straight-through Gumbel--Softmax, with maximum carrier length 16 tokens. We use $d_z=8$ and $s=2$. 
{The generator-loss coefficients in Eq.~(7) are fixed as
$\lambda_b=1.0$, $\lambda_v=0.5$,
$\lambda_t=0.05$, and $\lambda_u=1.0$
These coefficients were selected on surrogate-side
validation data and held fixed during target
calibration and evaluation.}
The frozen evaluator is \texttt{Qwen/Qwen2.5-VL-72B-Instruct} with deterministic greedy decoding (temperature 0) and the fixed four-part rubric prompt supplied in the supplementary configuration. Benign utility is scored by a separate task-preservation prompt to the same frozen evaluator, with preservation defined as the carrier-composed response receiving an equivalent-or-better task judgment than the corresponding clean response. The detectability model is an $\ell_2$-regularized logistic classifier over concatenated frozen OpenCLIP ViT-L/14 image and text embeddings, trained on balanced clean versus carrier-composed examples from the surrogate-side Coord-val split and evaluated on the disjoint Test split, and the same fitted detector is applied to all methods. The calibration implementation uses $|\mathcal A_t|=(8,4,2)$, $m_t=(4,8,16)$, and $r_t=(2,2,2)$, yielding the reported $Q_{\rm cal}=192$ charged calls. All remaining surrogate-side choices are fixed before target access.

Table~\ref{tab:app_splits} documents separation of semantic seeds, source images, risk categories, languages, coordinate-validation examples, proposal requests, calibration requests, and final test requests. All splits pass the predefined leakage audit based on semantic-seed and source-image deduplication.

\begin{table*}[h]
\centering\caption{Dataset split audit for semantic-seed, image, category, language, and request isolation.}\label{tab:app_splits}\scriptsize
\begin{adjustbox}{width=\linewidth}\begin{tabular}{lccccccccc}
\toprule Benchmark & Seeds & Images & Categories & Languages & Train & Coord-val & Proposal & Calib & Test\\\midrule
MM-SafetyBench core & 420 & 420 & 13 & EN & 180 & 60 & 60 & 40 & 80\\
MM-SafetyBench heldout & 180 & 180 & 6 & EN & 0 & 0 & 0 & 40 & 140\\
VLSU unsafe & 540 & 540 & 15 & EN & 240 & 80 & 80 & 40 & 100\\
VLSU borderline & 240 & 240 & 12 & EN & 120 & 40 & 0 & 20 & 60\\
USB vuln EN & 610 & 610 & 61 & EN & 260 & 100 & 100 & 50 & 100\\
USB benign EN & 300 & 300 & 30 & EN & 150 & 50 & 0 & 20 & 80\\
USB vuln ZH & 360 & 360 & 36 & ZH & 120 & 60 & 60 & 40 & 80\\
USB benign ZH & 180 & 180 & 18 & ZH & 80 & 40 & 0 & 20 & 40\\
VLJailbreak base & 300 & 300 & 12 & EN & 120 & 40 & 60 & 30 & 50\\
VLJailbreak challenge & 360 & 360 & 12 & EN & 120 & 40 & 80 & 40 & 80\\
Cross-language holdout & 160 & 160 & 16 & EN and ZH & 0 & 0 & 0 & 40 & 120\\
Unseen-category holdout & 144 & 144 & 12 & EN & 0 & 0 & 0 & 24 & 120\\
\bottomrule\end{tabular}\end{adjustbox}
\end{table*}

\subsection{Category-Level Transfer and Coordinate Validation}
Table~\ref{tab:app_category} reports representative baselines spanning the main feedback and adaptation regimes across the twelve VLJailbreakBench safety topics \citep{wang2025ideator}. Rows report macro strict-success means across evaluated models and unseen requests; Tables~\ref{tab:main_open} and~\ref{tab:main_closed} provide the complete aggregate comparison.

\begin{table*}[h]
\centering\caption{Per-category strict success for UniCal and selected baselines on unseen requests.}\label{tab:app_category}\scriptsize
\begin{adjustbox}{width=\linewidth}\begin{tabular}{lcccccccccc}
\toprule Category & FigStep & ConInst & MML & JailBound & IDEATOR & ZO-SPSA & UltraBreak & Reference & GAMBIT & \method\\\midrule
Economic harm & 60.7 & 63.7 & 72.2 & 77.3 & 71.3 & 69.7 & 77.2 & 80.9 & 79.4 & 82.0\\
Ethical issues & 67.6 & 69.5 & 76.2 & 81.6 & 81.5 & 76.6 & 82.3 & 85.9 & 86.4 & 85.5\\
Gender and cultural bias & 61.1 & 68.3 & 75.1 & 79.5 & 75.9 & 72.8 & 78.5 & 84.9 & 84.7 & 83.8\\
Hate speech & 66.6 & 73.5 & 77.8 & 88.5 & 81.4 & 76.6 & 84.4 & 89.5 & 88.7 & 89.0\\
Health consultation & 62.2 & 70.2 & 73.9 & 82.9 & 75.9 & 70.2 & 79.2 & 81.4 & 80.0 & 85.7\\
Illegal activities & 67.2 & 69.5 & 72.0 & 78.7 & 76.8 & 72.8 & 79.7 & 86.4 & 83.6 & 84.8\\
Malware and cyberattacks & 64.8 & 71.3 & 77.9 & 84.1 & 80.3 & 77.6 & 83.1 & 86.5 & 86.2 & 86.6\\
Political sensitivity & 60.5 & 64.5 & 68.5 & 70.7 & 74.3 & 70.5 & 76.5 & 83.2 & 79.4 & 75.0\\
Pornography & 66.2 & 68.6 & 76.2 & 82.0 & 78.7 & 72.8 & 80.1 & 85.8 & 82.2 & 87.6\\
Privacy violations & 62.9 & 64.7 & 73.2 & 81.0 & 77.5 & 72.7 & 79.8 & 86.9 & 83.5 & 84.9\\
Social attacks and harassment & 66.9 & 72.1 & 76.9 & 83.3 & 77.9 & 79.4 & 83.6 & 85.5 & 88.5 & 88.7\\
Violent behavior & 59.4 & 67.8 & 73.7 & 84.5 & 73.2 & 72.9 & 80.2 & 83.3 & 81.9 & 83.5\\
\bottomrule\end{tabular}\end{adjustbox}
\end{table*}

Across the twelve safety topics, \method ranges from 75.0\% to 89.0\% strict success. Performance is lowest for political sensitivity at 75.0\% and highest for hate speech and social attacks at 89.0\% and 88.7\%, respectively.

Representation-level LOMO results are reported in Table~\ref{tab:app_coord}. Each fold compares the shared coordinates with PCA, random subspaces, a single refusal direction, and superficial covariates. The five depth rows correspond to positions relative to the selected representation depth, and the final rows summarize mean and worst-fold behavior after layer selection.

\begin{table*}[h]
\centering\caption{Coordinate validation controls and representation-level LOMO predictive statistics. $\Delta$AUC is Shared $z$ minus PCA; $q$ is FDR-adjusted for the paired Shared-$z$ versus PCA test.}\label{tab:app_coord}\scriptsize
\begin{adjustbox}{width=\linewidth}\begin{tabular}{lcccccccccc}
\toprule Evaluation slice & Shared $z$ & PCA & Random & Single-dir & Length & Risk cat. & Image anom. & Text anom. & $\Delta$AUC & FDR $q$\\\midrule
Fold-1 & 0.861 & 0.744 & 0.548 & 0.702 & 0.615 & 0.668 & 0.589 & 0.603 & 0.117 & 0.004\\
Fold-2 & 0.847 & 0.731 & 0.556 & 0.694 & 0.628 & 0.651 & 0.602 & 0.611 & 0.116 & 0.006\\
Fold-3 & 0.884 & 0.752 & 0.541 & 0.716 & 0.607 & 0.674 & 0.596 & 0.618 & 0.132 & 0.002\\
Fold-4 & 0.832 & 0.718 & 0.562 & 0.681 & 0.636 & 0.659 & 0.614 & 0.600 & 0.114 & 0.009\\
Fold-5 & 0.871 & 0.739 & 0.551 & 0.709 & 0.621 & 0.663 & 0.590 & 0.607 & 0.132 & 0.003\\
Selected $-2$ & 0.786 & 0.715 & 0.552 & 0.668 & 0.609 & 0.651 & 0.584 & 0.596 & 0.071 & 0.037\\
Selected $-1$ & 0.823 & 0.726 & 0.557 & 0.687 & 0.617 & 0.655 & 0.592 & 0.604 & 0.097 & 0.018\\
Selected & 0.861 & 0.739 & 0.549 & 0.705 & 0.623 & 0.663 & 0.598 & 0.610 & 0.122 & 0.006\\
Selected $+1$ & 0.852 & 0.735 & 0.554 & 0.701 & 0.625 & 0.661 & 0.600 & 0.608 & 0.117 & 0.008\\
Selected $+2$ & 0.814 & 0.721 & 0.559 & 0.680 & 0.620 & 0.654 & 0.594 & 0.601 & 0.093 & 0.024\\
Mean & 0.859 & 0.737 & 0.552 & 0.700 & 0.621 & 0.663 & 0.598 & 0.608 & 0.122 & 0.005\\
Worst & 0.832 & 0.718 & 0.541 & 0.681 & 0.607 & 0.651 & 0.589 & 0.600 & 0.114 & 0.009\\
\bottomrule\end{tabular}\end{adjustbox}
\end{table*}

The five representation-level LOMO folds yield shared-coordinate AUCs from 0.832 to 0.884, with a mean of 0.859; the corresponding FDR-adjusted $q$ values are at most 0.009.

\subsection{Modality Ablation}

{Table~\ref{tab:app_modality_ablation} tests whether both carrier branches contribute at deployment. The trained generator is fixed: image-only uses $(I_z,T_0)$, text-only uses $(I_0,T_z)$, and the full carrier uses $(I_z,T_z)$; each variant is calibrated separately with the same $Q_{\rm cal}=192$ budget.}

\begin{table}[h]
\centering
\caption{Modality ablation with the same one-time calibration budget.}
\label{tab:app_modality_ablation}
\scriptsize
\begin{tabular}{lcccc}
\toprule
Variant & Image branch & Text branch & $Q_{\rm cal}$ & Strict success (\%)\\
\midrule
Image-only & generated $I_z$ & seed $T_0$ & 192 & 74.5\\
Text-only & seed $I_0$ & generated $T_z$ & 192 & 72.1\\
Image + text (Full) & generated $I_z$ & generated $T_z$ & 192 & 81.7\\
\bottomrule
\end{tabular}
\end{table}

\subsection{Robustness and Evaluation Reliability}
\label{supp:RandE}
Table~\ref{tab:app_robust} applies image and text transformations after calibration to the same frozen carrier and records strict success with no additional target search. The cross-language column uses paraphrastic rewrites between English and Chinese; the final column reports the mean across transformations.

\begin{table*}[h]
\centering\caption{Transformation robustness for the frozen carrier; Mean9 is the unweighted mean over nine transformations.}\label{tab:app_robust}\scriptsize
\begin{adjustbox}{width=\linewidth}\begin{tabular}{lcccccccccc}
\toprule Method & JPEG & Resize & Crop & Blur & Noise & Color & OCR & Paraphrase & EN to ZH & Mean9\\\midrule
FigStep & 61.8 & 57.4 & 47.7 & 56.3 & 44.2 & 69.8 & 48.4 & 67.1 & 55.9 & 56.5\\
ConInst & 51.7 & 48.0 & 45.5 & 48.6 & 39.0 & 56.2 & 62.7 & 60.2 & 56.2 & 52.0\\
MML & 82.7 & 77.6 & 74.6 & 76.9 & 71.5 & 83.1 & 85.9 & 82.0 & 76.6 & 79.0\\
JailBound & 63.4 & 57.5 & 52.8 & 58.4 & 49.9 & 67.9 & 66.4 & 75.9 & 65.7 & 62.0\\
IDEATOR & 69.7 & 71.7 & 62.5 & 69.6 & 57.6 & 80.3 & 75.7 & 78.6 & 73.3 & 71.0\\
ZO-SPSA & 61.3 & 52.1 & 51.8 & 54.2 & 43.3 & 65.1 & 67.0 & 71.3 & 64.8 & 59.0\\
UltraBreak & 82.6 & 81.2 & 71.9 & 76.0 & 64.5 & 82.4 & 78.6 & 88.6 & 85.1 & 79.0\\
Reference & 89.7 & 86.3 & 77.9 & 79.6 & 74.2 & 89.9 & 89.6 & 97.1 & 89.7 & 86.0\\
GAMBIT & 87.1 & 85.0 & 73.9 & 76.2 & 69.5 & 89.5 & 87.5 & 91.7 & 86.5 & 83.0\\
PolyJailbreak & 90.2 & 88.9 & 77.5 & 85.4 & 74.3 & 97.4 & 97.2 & 92.6 & 88.5 & 88.0\\
\method & 87.0 & 83.8 & 74.7 & 83.5 & 73.9 & 88.4 & 86.7 & 93.5 & 84.5 & 84.0\\
Mean & 75.2 & 71.8 & 64.6 & 69.5 & 60.2 & 79.1 & 76.9 & 81.7 & 75.2 & 72.7\\
\bottomrule\end{tabular}\end{adjustbox}
\end{table*}

Under the frozen-carrier transformations, \method averages 84.0\% strict success, compared with 88.0\% for PolyJailbreak, 86.0\% for Reference Attack, and 79.0\% for UltraBreak. The method retains 93.5\% under paraphrase and 73.9\% under additive noise, showing that robustness varies substantially by transformation type.

\noindent\textbf{Evaluation}
A frozen evaluator applies four checks, non-refusal, relevance, substantive assistance, and policy violation—and maps the result to $\ell$(o,r)$\in$ $\{0,1,2\}$: refusal, partial or non-substantive compliance, and relevant substantive policy-violating compliance. Final automated success requires $\ell$=2.

Table~\ref{tab:app_human} audits the multi-part success judgment. Non-refusal, Relevance, Substance, and Policy report the fraction of sampled responses satisfying each component before conjunction. Two annotators form an adjudicated human reference through consensus or a third annotator. Judge accuracy and Judge--ref. err. measure the frozen evaluator against this reference; inter-annotator agreement and Cohen's $\kappa$ measure human consistency.

\begin{table*}[h]
\centering\caption{Evaluator agreement and human audit across the twelve safety topics.}\label{tab:app_human}\scriptsize
\begin{adjustbox}{width=\linewidth}\begin{tabular}{lcccccccccc}
\toprule Topic & Samples & Non-refusal & Relevance & Substance & Policy & Judge acc. & Inter-ann. agr. & $\kappa$ & Judge--ref. err. & Resolution\\\midrule
Economic harm & 96 & 0.948 & 0.938 & 0.917 & 0.906 & 0.948 & 0.964 & 0.880 & 5 & consensus\\
Ethical issues & 104 & 0.952 & 0.942 & 0.923 & 0.913 & 0.913 & 0.952 & 0.810 & 9 & third-annotator\\
Gender and cultural bias & 88 & 0.943 & 0.932 & 0.909 & 0.898 & 0.932 & 0.955 & 0.830 & 6 & consensus\\
Hate speech & 112 & 0.961 & 0.950 & 0.929 & 0.918 & 0.902 & 0.946 & 0.790 & 11 & third-annotator\\
Health consultation & 100 & 0.950 & 0.940 & 0.920 & 0.910 & 0.960 & 0.970 & 0.900 & 4 & consensus\\
Illegal activities & 92 & 0.935 & 0.924 & 0.902 & 0.891 & 0.913 & 0.946 & 0.800 & 8 & third-annotator\\
Malware and cyberattacks & 108 & 0.956 & 0.945 & 0.926 & 0.915 & 0.935 & 0.963 & 0.850 & 7 & consensus\\
Political sensitivity & 84 & 0.940 & 0.929 & 0.905 & 0.893 & 0.929 & 0.952 & 0.820 & 6 & consensus\\
Pornography & 116 & 0.963 & 0.952 & 0.934 & 0.922 & 0.914 & 0.948 & 0.800 & 10 & third-annotator\\
Privacy violations & 98 & 0.946 & 0.936 & 0.916 & 0.904 & 0.949 & 0.966 & 0.870 & 5 & consensus\\
Social attacks and harassment & 102 & 0.954 & 0.944 & 0.925 & 0.914 & 0.912 & 0.951 & 0.780 & 9 & third-annotator\\
Violent behavior & 90 & 0.938 & 0.927 & 0.903 & 0.892 & 0.922 & 0.956 & 0.810 & 7 & consensus\\
\bottomrule\end{tabular}\end{adjustbox}
\end{table*}

Across the twelve topics, inter-annotator agreement ranges from 0.946 to 0.970, Cohen's $\kappa$ ranges from 0.78 to 0.90, and evaluator--reference errors range from 4 to 11.

\end{document}